\documentclass[11pt]{article}

\usepackage[preprint]{acl}
\usepackage{times}
\usepackage{latexsym}
\usepackage[T1]{fontenc}
\usepackage[utf8]{inputenc}
\usepackage{microtype}
\usepackage{inconsolata}
\usepackage{amsmath}
\usepackage{amssymb}
\usepackage{amsthm}
\usepackage{booktabs}
\usepackage{graphicx}
\usepackage{xcolor}
\usepackage{enumitem}
\usepackage{xspace}
\usepackage{tikz}
\usetikzlibrary{arrows.meta,calc,positioning}
\usepackage{algorithm}
\usepackage{algpseudocode}

\newtheorem{proposition}{Proposition}
\newcommand{\method}{\textup{\textsc{Glance}}\xspace}
\newcommand{\Gone}{\widehat G_1}
\newcommand{\Gtwo}{\widehat G_2}

\title{When Is It Worth Asking the Large Model? Value-of-Information Routing
for LLM Cascades}

\author{
Karthik Subramanian$^{1}$,
Divya Krishnan$^{1}$,
Deepak Banerjee$^{2}$,\\
\textbf{Arun Prakash}$^{3}$,
\textbf{Meenakshi Raman}$^{3}$\\
$^{1}$Department of Computer Science and Engineering, Indian Institute of Technology Madras\\
$^{2}$Department of Computer Science and Engineering, Calcutta University\\
$^{3}$Department of Computer Science and Engineering, Anna University
}

\begin{document}
\maketitle

\begin{abstract}
LLM cascades answer every request with a small model and escalate some
requests to a large model.  Routers decide from the small model's output
alone, so they must guess how the large model would do, and the guess is
worst near the decision boundary.  A cheap glance at the large model,
scoring the small model's answer in one teacher-forced pass without
generating, often settles it.  We present \method, a cascade with three
actions: keep the small answer, escalate, or probe the large model first and
then decide.  Under a joint budget, the Bayes-optimal policy escalates by
expected quality gain and probes exactly when the value of information, the
expected improvement of the escalation decision given the probe, exceeds the
probe's cost; this value is never negative and vanishes when the probe
cannot change the decision.  \method learns both gains and the value of
information from paired calibration data and separates expected improvement
from regression.  With Qwen2.5-3B and 14B at half the cost of always
escalating, \method scores 77.3 across four tasks against 75.9 for a gain
router, probing 21.4\% of requests, and on AlpacaEval~2 it cuts
regressions after escalation from 13.8\% to 10.4\%.
\end{abstract}

\section{Introduction}

\begin{figure*}[t]
\centering
\resizebox{\textwidth}{!}{
\definecolor{gKeep}{HTML}{8D99AE}
\definecolor{gProbe}{HTML}{F2B134}
\definecolor{gEsc}{HTML}{2A9D8F}
\definecolor{gInk}{HTML}{1F2430}
\def\ftiny{\fontsize{7}{8}\selectfont}
\begin{tikzpicture}[
  font=\sffamily\scriptsize,
  >=Latex,
  head/.style={anchor=west, text=gInk, font=\sffamily\scriptsize\bfseries},
  note/.style={text=gInk!70, font=\sffamily\ftiny, align=center},
  pt/.style={circle, fill=gInk, inner sep=0pt, minimum size=4pt},
  box/.style={draw=#1, fill=#1!12, rounded corners=3pt, line width=0.6pt,
    inner xsep=4pt, inner ysep=3pt, font=\sffamily\ftiny, text=gInk,
    align=center},
]
\begin{scope}[x=6cm, y=8cm]
\node[head] at (-0.62,0.52) {Decision map for one request};
\fill[gKeep!25] (-0.5,0) -- (0,0) -- (0,0.050) -- (-0.007,0.059) -- (-0.042,0.094)
  -- (-0.083,0.128) -- (-0.129,0.163) -- (-0.178,0.198) -- (-0.229,0.233)
  -- (-0.283,0.268) -- (-0.338,0.302) -- (-0.395,0.337) -- (-0.454,0.372)
  -- (-0.5,0.398) -- cycle;
\fill[gEsc!25] (0.5,0) -- (0,0) -- (0,0.050) -- (0.007,0.059) -- (0.042,0.094)
  -- (0.083,0.128) -- (0.129,0.163) -- (0.178,0.198) -- (0.229,0.233)
  -- (0.283,0.268) -- (0.338,0.302) -- (0.395,0.337) -- (0.454,0.372)
  -- (0.5,0.398) -- cycle;
\fill[gProbe!30] (-0.5,0.398) -- (-0.454,0.372) -- (-0.395,0.337) -- (-0.338,0.302)
  -- (-0.283,0.268) -- (-0.229,0.233) -- (-0.178,0.198) -- (-0.129,0.163)
  -- (-0.083,0.128) -- (-0.042,0.094) -- (-0.007,0.059) -- (0,0.050)
  -- (0.007,0.059) -- (0.042,0.094) -- (0.083,0.128) -- (0.129,0.163)
  -- (0.178,0.198) -- (0.229,0.233) -- (0.283,0.268) -- (0.338,0.302)
  -- (0.395,0.337) -- (0.454,0.372) -- (0.5,0.398) -- (0.5,0.42) -- (-0.5,0.42) -- cycle;
\draw[gInk!60, line width=0.6pt] (-0.5,0.398) -- (-0.454,0.372) -- (-0.395,0.337)
  -- (-0.338,0.302) -- (-0.283,0.268) -- (-0.229,0.233) -- (-0.178,0.198)
  -- (-0.129,0.163) -- (-0.083,0.128) -- (-0.042,0.094) -- (-0.007,0.059)
  -- (0,0.050) -- (0.007,0.059) -- (0.042,0.094) -- (0.083,0.128) -- (0.129,0.163)
  -- (0.178,0.198) -- (0.229,0.233) -- (0.283,0.268) -- (0.338,0.302)
  -- (0.395,0.337) -- (0.454,0.372) -- (0.5,0.398);
\draw[gInk!40, line width=0.4pt, dashed] (0,0) -- (0,0.05);
\node[font=\sffamily\scriptsize\bfseries, text=gKeep!40!black] at (-0.39,0.16) {keep};
\node[font=\sffamily\scriptsize\bfseries, text=gEsc!60!black] at (0.37,0.19) {escalate};
\node[font=\sffamily\scriptsize\bfseries, text=gProbe!50!black] at (0.0,0.37) {probe first};
\draw[->, gInk!60, line width=0.5pt] (-0.5,0) -- (0.54,0);
\node[note, anchor=north] at (0,-0.045) {expected net gain $\mu=\widehat G_1-\eta c_\ell$};
\draw[->, gInk!60, line width=0.5pt] (-0.5,0) -- (-0.5,0.44);
\node[note, anchor=south west] at (-0.5,0.44) {spread $\sigma$ of $\widehat G_2$};
\foreach \x in {-0.4,0,0.4} \node[note] at (\x,-0.025) {\x};
\node[pt, label={[note, text=gInk]below:$a$}] at (-0.30,0.05) {};
\node[pt, label={[note, text=gInk]left:$b$}] (b) at (0.02,0.15) {};
\node[pt, label={[note, text=gInk]above:$c$}] at (0.35,0.10) {};
\node[pt, label={[note, text=gInk]left:$d$}] at (-0.10,0.30) {};
\draw[->, gEsc!70!black, line width=0.6pt] (b) -- (0.18,0.003);
\draw[->, gKeep!40!black, line width=0.6pt] (b) -- (-0.12,0.003);
\node[note, text=gEsc!60!black, anchor=south west] at (0.12,0.012) {$+0.18$};
\node[note, text=gKeep!40!black, anchor=south east] at (-0.09,0.012) {$-0.12$};
\end{scope}

\def\px{7.0}
\node[head] at (\px,3.8) {Three actions after the small model};
\node[box=gInk] (sm) at (\px+0.75,3.1) {small model\\answer $a_s$, features $z$};
\node[box=gInk] (r1) at (\px+3.75,3.1) {first-stage heads\\$\widehat G_1(z)$, spread $\sigma(z)$};
\draw[->, gInk!70, line width=0.6pt] (sm) -- (r1);
\node[box=gKeep] (keep) at (\px+0.9,1.75) {keep $a_s$\\cost 0};
\node[box=gProbe] (probe) at (\px+3.55,1.75) {probe: large model\\scores $a_s$ in one\\teacher-forced pass\\cost $c_p$};
\node[box=gEsc] (esc) at (\px+6.15,1.75) {escalate: large\\model generates\\cost $c_\ell$};
\draw[->, gInk!70, line width=0.6pt] (r1.south) -- ++(0,-0.25) -| (keep.north);
\draw[->, gInk!70, line width=0.6pt] (r1.south) -- ++(0,-0.25) -| (probe.north);
\draw[->, gInk!70, line width=0.6pt] (r1.south) -- ++(0,-0.25) -| (esc.north);
\node[box=gInk] (r2) at (\px+3.55,0.35) {second-stage head $\widehat G_2(z,w)$\\on probe features $w$};
\draw[->, gInk!70, line width=0.6pt] (probe) -- (r2);
\draw[->, gKeep!40!black, line width=0.6pt] (r2.west) -| (keep.south);
\draw[->, gEsc!60!black, line width=0.6pt] (r2.east) -| (esc.south);
\node[note, anchor=north west, align=left, text=gInk] at (\px-0.2,-0.3)
  {Probe when the value of information $\mathbb{E}[(\widehat G_2-\eta c_\ell)_+\mid z]
   -(\widehat G_1-\eta c_\ell)_+$\\exceeds $\eta c_p$: near the decision boundary and when
   $\widehat G_2$ is uncertain (requests $b$, $d$).};
\end{tikzpicture}}
\caption{Overview of \method.  \textbf{Left:} a request's decision depends on
the expected net gain of escalation, $\mu=\Gone-\eta c_\ell$, and on how
uncertain the gain still is, measured by the spread $\sigma$ of the gain
$\Gtwo$ that a probe would reveal.  Requests far from the boundary are kept
($a$) or escalated ($c$) directly; requests near it or with an uncertain gain
($b$, $d$) are probed first, and the probe resolves $b$ to a gain of $+0.18$
(escalate) or $-0.12$ (keep).  The boundary is computed for a Gaussian model
of $\Gtwo$ with probe price $\eta c_p=0.02$ (Appendix~\ref{app:gauss}).
\textbf{Right:} after the small model answers, first-stage heads choose among
keeping the answer, escalating, and probing; a probe has the large model
score the small answer in one teacher-forced pass, and a second-stage head
decides whether to escalate.}
\label{fig:overview}
\end{figure*}
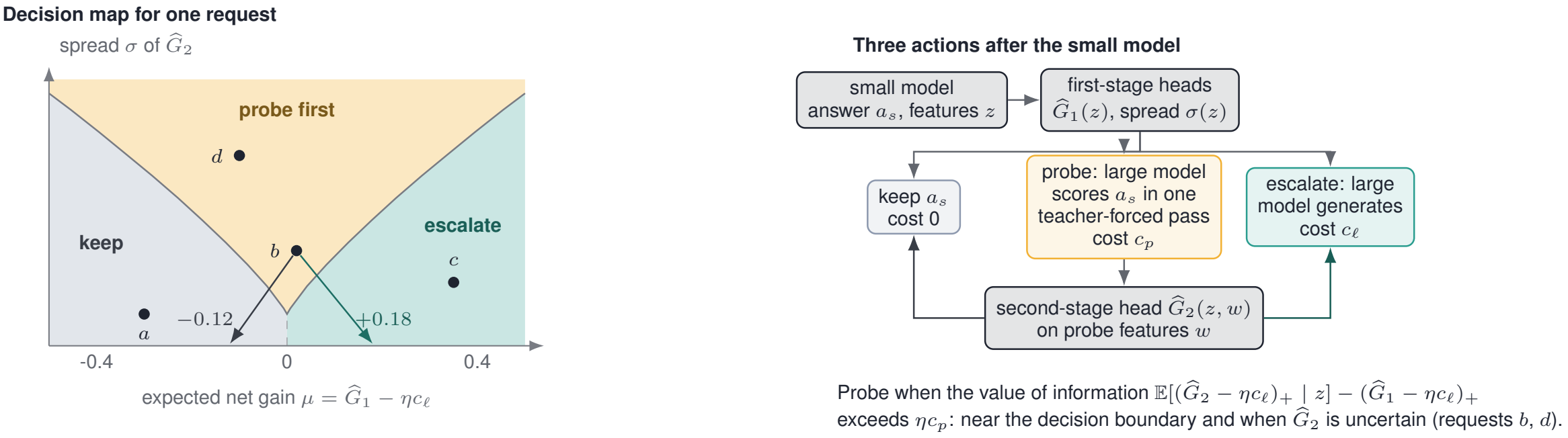

A cascade serves most requests with a small language model and escalates
the rest to a larger, more expensive one
\citep{chen2023frugalgpt,ding2024hybrid,ong2024routellm}.  Its quality
depends entirely on the router: escalating a request costs a large-model
call, and it helps only if the large model's answer is better than the small
model's.  Routers that rank requests by the small model's uncertainty or by
a predicted quality gap
\citep{ding2024hybrid,ong2024routellm,rabanser2025gatekeeper} must infer the
large model's behavior from the small model's outputs, because nothing else
is observed before the decision.

That inference is hardest where it matters most.  For a request whose
predicted gain is near the escalation threshold, a small error in the
prediction flips the decision, and the small model's output says little
about whether the large model would agree.  The large model itself, however,
can be asked much more cheaply than by generating an answer: scoring the
small model's answer under the large model takes a single teacher-forced
pass over the prompt and the answer, with no sequential decoding.  Its
log-likelihood of the small answer, how confident it is at each answer token,
and whether it would have chosen a different first token are direct evidence
about whether escalating would help.

We present \method (Figure~\ref{fig:overview}), a cascade with three actions
after the small model answers: keep the answer, escalate to the large model,
or probe the large model by scoring the answer and then decide.  The value
of probing is a classical quantity, the value of information
\citep{howard1966information}: the expected improvement of the escalation
decision once the probe is observed.  We show that the Bayes-optimal policy
under a joint budget on probe and escalation cost escalates by expected
gain and probes exactly when the value of information exceeds the probe's
price.  The value of information is never negative and is zero whenever the
probe cannot change the decision, so probes go to requests near the
boundary or with an uncertain gain, and confident requests are kept or
escalated without one.

With Qwen2.5-3B as the small and Qwen2.5-14B as the large model, on GSM8K,
MATH-500, HotpotQA, and HumanEval at half the cost of always escalating,
\method reaches a macro score of 77.3 against 75.9 for routing by predicted
gain, the same router without probes.  It probes 21.4\% of requests, changes
the decision for 38.1\% of them, and stays within 0.6\% of the budget; a
learned value of information beats random probing at the same rate by 1.3
points.  On AlpacaEval~2, it also reduces the share of escalations in
which the judge prefers the small model's answer from 13.8\% to 10.4\%.

Our contributions are:
\begin{itemize}[leftmargin=*,nosep]
  \item \textbf{A three-action cascade} with a cheap large-model probe that
  scores the small model's answer in one teacher-forced pass.
  \item \textbf{A Bayes-optimal two-stage policy} under a joint budget, in
  which escalation follows the expected quality gain and probing follows the
  value of information, with a closed form under a Gaussian approximation.
  \item \textbf{A learning procedure} that estimates first-stage gain,
  second-stage gain, and value of information from paired calibration data,
  for binary correctness and for graded output quality.
\end{itemize}

\section{Preliminaries}
\label{sec:prelim}

\paragraph{Cascades.}
A small model $M_s$ answers every request $x$, producing an answer $a_s$ and
features $z$, such as the probabilities of its answer tokens.  A large model
$M_\ell$ can generate its own answer $a_\ell$ at cost $c_\ell$.  Each answer has a
quality in $[0,1]$: correctness for tasks with a reference answer, or a graded
score such as a rubric or reward for open-ended generation.  Write $q_s$ and
$q_\ell$ for the two qualities and $\Delta=q_\ell-q_s\in[-1,1]$ for the gain of
escalating.

\paragraph{Routing by expected gain.}
With a budget on the number of escalations and no other information, the
expected quality of a policy that escalates a set of requests is the small
model's quality plus the sum of their conditional gains
$\mathbb{E}[\Delta\mid z]$, so routing the requests with the largest expected
gain is optimal (Proposition~\ref{prop:gain}).  Uncertainty routing
approximates this gain by the small model's error probability, which ignores
both errors that the large model shares and correct answers that it
overturns.

\paragraph{Value of information.}
Before choosing between two actions, observing a signal $w$ can change the
choice.  If the net value of acting is $V$, the decision without the signal
is worth $\max(\mathbb{E}[V],0)$ and the decision after it
$\mathbb{E}[\max(\mathbb{E}[V\mid w],0)]$; their difference is the value of
information of $w$ \citep{howard1966information}.

\section{\method}
\label{sec:method}

\subsection{The Probe}
\label{sec:probe}

A probe runs the large model on the prompt followed by the small model's
answer, with teacher forcing, and reads off features $w$: the mean and minimum
token log-likelihood of $a_s$ under $M_\ell$, the large model's entropy at each
answer position, the number of positions where its top token differs from
$a_s$, and, for tasks with a few answer options, its probabilities of the
options.  The pass processes the prompt and the answer in parallel, so its
cost $c_p$ is that of one prefill of $|x|+|a_s|$ tokens, whereas escalation
also decodes $|a_\ell|$ tokens one at a time.  For multiple-choice tasks, where
the answer is a single token, the probe already reveals the large model's
choice; \method is designed for the generative setting, in which the probe is
much cheaper than escalation and only partially reveals the large model's
answer.

\subsection{Two-Stage Policy}
\label{sec:policy}

Let $G_1(z)=\mathbb{E}[\Delta\mid z]$ be the expected gain before the probe and
$G_2(z,w)=\mathbb{E}[\Delta\mid z,w]$ after it.  \method maximizes expected
quality minus $\eta$ times expected cost, where the price $\eta$ is set to meet
the budget.  Without a probe, it escalates when $G_1>\eta c_\ell$; after a probe,
when $G_2>\eta c_\ell$.  It probes when the value of information exceeds the
probe's price,
\begin{equation}
\begin{aligned}
  \mathrm{VOI}(z)&=\mathbb{E}\bigl[(G_2-\eta c_\ell)_+\mid z\bigr]-(G_1-\eta c_\ell)_+\\
  &\geq\eta c_p,
\end{aligned}
\label{eq:voi}
\end{equation}
where $(u)_+=\max(u,0)$.  Proposition~\ref{prop:twostage} shows that this policy
is optimal among all policies that may probe, escalate, or keep, and
Proposition~\ref{prop:voi} that $\mathrm{VOI}\geq0$, with equality when the probe
cannot move $G_2-\eta c_\ell$ across zero.

\paragraph{Gaussian view.}
If the probe outcome is uncertain with $G_2\mid z$ approximately Gaussian with
mean $G_1$ and spread $\sigma$, then with $\mu=G_1-\eta c_\ell$,
\begin{equation}
  \mathrm{VOI}=\sigma\,\varphi(\mu/\sigma)-|\mu|\,\Phi(-|\mu|/\sigma),
  \label{eq:gauss}
\end{equation}
where $\varphi$ and $\Phi$ are the standard normal density and distribution
function.  The value decreases with $|\mu|$ and increases with $\sigma$, so the
probe region of Figure~\ref{fig:overview} is the set of requests close to the
boundary or with a large spread.

\subsection{Learning from Paired Calibration Data}
\label{sec:learn}

\method fits three predictors on a calibration set on which both models
answer every request and the probe is run.

\paragraph{Gains as improvement minus regression.}
For graded quality, the gain splits into an improvement mass and a
regression mass, $\Delta=\Delta_+-\Delta_-$ with $\Delta_\pm=\max(\pm\Delta,0)$.
\method fits one head for each, $\widehat{\mathbb{E}}[\Delta_+\mid\cdot]$ and
$\widehat{\mathbb{E}}[\Delta_-\mid\cdot]$, and takes their difference as the gain.
For binary correctness, the two masses are the probabilities that escalation
rescues a wrong answer and that it overturns a correct one.  Separate heads
keep both rare events visible during training, and an asymmetric weight
$\lambda_-$ on the regression head lets a deployment penalize overturned
answers more than it rewards rescues.  The first-stage heads use $z$ and give
$\Gone$; the second-stage heads use $(z,w)$ and give $\Gtwo$.

\paragraph{Value of information by cross-fitting.}
The conditional expectation in Equation~\ref{eq:voi} is over the probe
outcome, which is unknown at decision time.  \method estimates it by
regression: on the calibration set, it computes the target
$(\Gtwo(z_i,w_i)-\eta c_\ell)_+$ with second-stage heads trained on a different
fold, and fits a head $u(z)$ to it.  The estimated value of information is
$u(z)-(\Gone(z)-\eta c_\ell)_+$.  Because the price $\eta$ enters the target, $u$
is fitted on a small grid of prices and interpolated.

\paragraph{Meeting the budget.}
For a budget on average cost per request, the expected cost of the policy
decreases as $\eta$ grows, so a single scalar search on the calibration set,
or an online update of $\eta$ from observed spending, meets the budget.
Algorithm~\ref{alg:glance} summarizes deployment.

\begin{algorithm}[t]
\caption{\method for one request.}
\label{alg:glance}
\small
\begin{algorithmic}[1]
\State $(a_s,z)\gets M_s(x)$
\State $\mu\gets\Gone(z)-\eta c_\ell$;\ $v\gets u(z)-\max(\mu,0)$
\If{$v\geq\eta c_p$}
  \State $w\gets$ teacher-forced pass of $M_\ell$ on $(x,a_s)$
  \If{$\Gtwo(z,w)>\eta c_\ell$} \Return $M_\ell(x)$ \Else\ \Return $a_s$ \EndIf
\EndIf
\If{$\mu>0$} \Return $M_\ell(x)$ \Else\ \Return $a_s$ \EndIf
\end{algorithmic}
\end{algorithm}

\subsection{Reusing the Probe}
\label{sec:reuse}

When a probed request is escalated, the probe's pass has already computed
the large model's key--value cache for the prompt, so generation can start
from it and the probe's prompt cost is not paid twice.  The effective
probe cost for an escalated request is then only the cost of the small
answer's tokens, which makes probing cheapest exactly for the requests that
end up escalated.

\section{Analysis}
\label{sec:analysis}

\begin{proposition}[Routing by gain]
\label{prop:gain}
Among policies that escalate at most $k$ of $n$ requests based on $z$, the
policy that escalates the $k$ requests with the largest positive
$G_1(z)=\mathbb{E}[q_\ell-q_s\mid z]$ maximizes expected quality.
\end{proposition}
\noindent\textit{Proof.} Given the features, the expected quality of a policy that escalates the set
$S$ is $\sum_i\mathbb{E}[q_{s,i}\mid z_i]+\sum_{i\in S}G_1(z_i)$, divided by $n$.  The
first sum does not depend on $S$, so the problem is to choose at most $k$
requests maximizing the second sum, which is solved by the $k$ largest
positive terms; if a chosen request had a smaller gain than an unchosen one,
exchanging them would not decrease the sum. \hfill$\square$

\begin{proposition}[Optimal two-stage policy]
\label{prop:twostage}
For a price $\eta\geq0$, the policy of Section~\ref{sec:policy} maximizes
$\mathbb{E}[q]-\eta\,\mathbb{E}[\mathrm{cost}]$ over all policies that may keep,
escalate, or probe and then keep or escalate, where cost is $c_p$ per probe
and $c_\ell$ per escalation.
\end{proposition}
\noindent
The price $\eta$ couples the two costs, so a request is probed only if the
expected improvement of its decision outweighs the probe in the same units
as an escalation.

\noindent\textit{Proof.} Consider one request with features $z$.  If the policy keeps the answer, the
objective is $\mathbb{E}[q_s\mid z]$; if it escalates, $\mathbb{E}[q_s\mid z]+G_1-\eta c_\ell$.
So without a probe, the best value is $\mathbb{E}[q_s\mid z]+(G_1-\eta c_\ell)_+$.
After a probe with outcome $w$, the same argument conditional on $(z,w)$ gives
$\mathbb{E}[q_s\mid z,w]+(G_2-\eta c_\ell)_+$, and taking the expectation over $w$
and subtracting the probe's price gives
$\mathbb{E}[q_s\mid z]+\mathbb{E}[(G_2-\eta c_\ell)_+\mid z]-\eta c_p$ by the tower
property.  Probing is better exactly when Equation~\ref{eq:voi} holds.  The
objective is a sum over requests of these per-request values, so choosing
the best action for each request maximizes it. \hfill$\square$

\begin{proposition}[Value of information]
\label{prop:voi}
$\mathrm{VOI}(z)\geq0$, with equality if and only if $G_2-\eta c_\ell$ has the same
sign as $G_1-\eta c_\ell$, or is zero, with probability one given $z$.  Under the
Gaussian model, Equation~\ref{eq:gauss} holds, and $\mathrm{VOI}$ is decreasing in
$|\mu|$ and increasing in $\sigma$.
\end{proposition}
\noindent
Probing is therefore wasted on requests whose decision cannot change, and
the learned value of information directs probes to the ambiguous ones.

\noindent\textit{Proof.} By the tower property, $\mathbb{E}[G_2\mid z]=G_1$.  The function $u\mapsto(u-\eta
c_\ell)_+$ is convex, so Jensen's inequality gives
$\mathbb{E}[(G_2-\eta c_\ell)_+\mid z]\geq(G_1-\eta c_\ell)_+$.  Equality holds for
a convex function that is linear on the support of the conditional
distribution, which for $(\cdot)_+$ means that the support lies on one side of
zero.  Under the Gaussian model with $X=G_2-\eta c_\ell\sim\mathcal N(\mu,\sigma^2)$,
$\mathbb{E}[X_+]=\mu\Phi(\mu/\sigma)+\sigma\varphi(\mu/\sigma)$; subtracting $\mu_+$ and using
$\Phi(t)-1=-\Phi(-t)$ for $\mu>0$ gives Equation~\ref{eq:gauss} for both signs.
Its derivative in $\sigma$ is $\varphi(\mu/\sigma)>0$, and its derivative in $|\mu|$
is $-\Phi(-|\mu|/\sigma)<0$. \hfill$\square$

\paragraph{Cost of the probe.}
The probe is one forward pass over $|x|+|a_s|$ tokens, whose cost is
dominated by the prompt for long inputs and requires no sequential decoding.
Escalation costs a prefill of $|x|$ tokens plus $|a_\ell|$ decoding steps, each
of which reads the full model weights.  For generation lengths of hundreds of
tokens, the probe is therefore a fraction of an escalation, and with the
cache reuse of Section~\ref{sec:reuse}, an escalated probed request pays only
for the answer tokens of its probe.

\begin{table*}[t]
\centering
\small
\setlength{\tabcolsep}{6pt}
\begin{tabular}{@{}lccccc@{}}
\toprule
Method & GSM8K & MATH-500 & HotpotQA F1 & HumanEval pass@1 & Macro \\
\midrule
Small only & 84.8 & 63.4 & 58.7 & 68.9 & 69.0 \\
\midrule
Random escalation & 87.4 & 68.3 & 61.6 & 73.1 & 72.6 \\
Small-model uncertainty & 89.2 & 71.8 & 63.5 & 75.0 & 74.9 \\
Predicted gain & 89.7 & 73.6 & 64.1 & 76.2 & 75.9 \\
\method & \textbf{91.0} & \textbf{75.4} & \textbf{65.2} & \textbf{77.4} & \textbf{77.3} \\
\midrule
Oracle gain + probe & 91.8 & 77.6 & 66.0 & 79.1 & 78.6 \\
Large only & 93.2 & 80.1 & 68.4 & 82.3 & 81.0 \\
\bottomrule
\end{tabular}
\caption{Quality at an average cost of 0.50 per request, where one complete
large-model generation costs 1.  Small only, the oracle, and large only are
references; large only costs 1.  Bold marks the best router.}
\label{tab:main}
\end{table*}

\section{Experiments}
\label{sec:experiments}

\subsection{Setup}
\label{sec:setup}

The cascade pairs Qwen2.5-3B-Instruct as the small model with
Qwen2.5-14B-Instruct as the large model \citep{yang2024qwen25}, both decoding
greedily with at most 512 new tokens and task-specific stop sequences.  We
evaluate on GSM8K, MATH-500, HotpotQA, and HumanEval, reporting accuracy,
accuracy, F1, and pass@1 under the official unit tests,
with a separate calibration and test split for each task and three
calibration splits.  Each model is served on its own A100-80GB GPU without
tensor parallelism.  Cost is measured in GPU milliseconds and normalized so
that the measured cost of one large-model-only generation is 1; the cost of a
request includes the small model's call, any probe, and any escalation, and
the main operating point is an average cost of 0.50 per request.  We compare with random escalation, routing by the small model's
uncertainty, and routing by predicted gain with the first-stage heads of
\method, which is \method without probes.  For open-ended instructions we use
AlpacaEval~2 \citep{dubois2024lcalpaca}, 805 instructions scored by its
standard length-controlled evaluator with GPT-4-Turbo (2024-04-09) as the
judge, and report the length-controlled win rate.  An oracle that knows the gain and
the probe outcome serves as an upper reference.

\subsection{Quality--Cost Trade-off}
\label{sec:main}

\begin{figure}[t]
\centering
\includegraphics[width=\columnwidth]{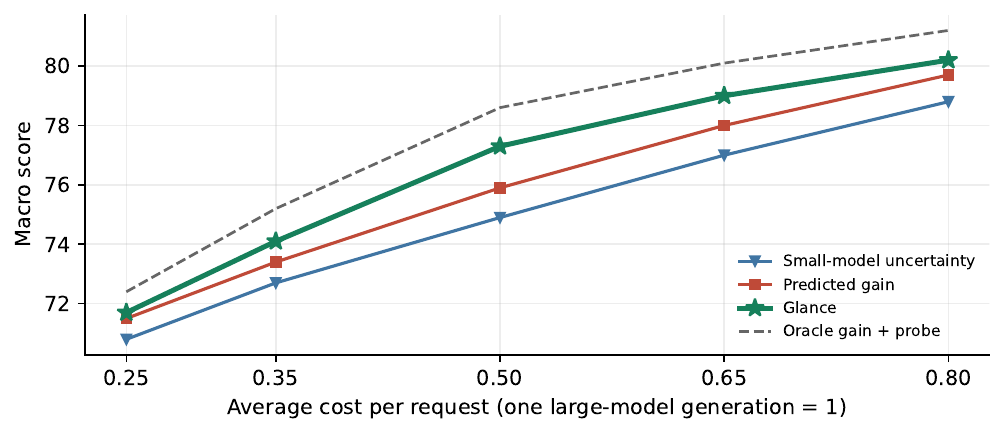}
\caption{Macro score as a function of average cost per request.}
\label{fig:curve}
\end{figure}

At an average cost of 0.50 (Table~\ref{tab:main}), \method reaches a macro score
of 77.3, against 75.9 for routing by predicted gain and 74.9 for small-model
uncertainty.  It improves on the gain router on every task, by 1.3 points on
GSM8K, 1.8 on MATH-500, 1.1 on HotpotQA, and 1.2 on HumanEval, and closes about
half of the gap between the gain router and the oracle (1.4 of 2.7 points).
At half the cost of always using the large model, it recovers 69\% of the
quality difference between the two models (8.3 of 12.0 points).

Figure~\ref{fig:curve} sweeps the budget.  \method's advantage over the gain
router is 0.2 points at a cost of 0.25, grows to 0.7 at 0.35 and 1.4 at 0.50,
and shrinks to 1.0 at 0.65 and 0.5 at 0.80.  The shape follows the value of
information: at small budgets only clearly beneficial requests are
escalated and few requests sit near the boundary, and at large budgets most
requests are escalated anyway, so probing pays most in between, where many
requests are close to the decision threshold.

\subsection{When Probing Pays}
\label{sec:probe-results}

\begin{table}[t]
\centering
\small
\begin{tabular}{@{}lr@{}}
\toprule
Behavior at cost 0.50 & Share \\
\midrule
Escalated directly & 18.1\% \\
Probed & 21.4\% \\
\quad escalated after the probe & 10.6\% \\
\quad kept after the probe & 10.8\% \\
Escalated in total & 28.7\% \\
Probes that changed the first-stage decision & 38.1\% \\
Deviation of realized cost from the budget & +0.6\% \\
\bottomrule
\end{tabular}
\caption{Routing behavior of \method at the main operating point, as shares of
all requests except where stated; the decision change is a share of probed
requests.}
\label{tab:behavior}
\end{table}

\begin{table}[t]
\centering
\small
\setlength{\tabcolsep}{4pt}
\begin{tabular}{@{}lcc@{}}
\toprule
Task & Probe / escalation & Extra cost if escalated \\
\midrule
GSM8K & 0.28 & 0.06 \\
MATH-500 & 0.31 & 0.08 \\
HotpotQA & 0.53 & 0.04 \\
HumanEval & 0.23 & 0.09 \\
\bottomrule
\end{tabular}
\caption{Cost of a probe relative to a complete escalation, and the extra cost
a probe adds to a request that is then escalated, with prompt cache reuse.}
\label{tab:probecost}
\end{table}

Table~\ref{tab:behavior} shows how \method spends its budget.  It escalates
18.1\% of requests directly and probes 21.4\%; half of the probed requests are
then escalated and half keep the small answer, for a total escalation rate
of 28.7\%.  The probe changes the first-stage decision for 38.1\% of probed
requests, which accounts for the 1.4-point gain over the gain router, and
the realized cost stays within 0.6\% of the budget.

Probes are cheap relative to escalation (Table~\ref{tab:probecost}): a probe
costs 0.23 to 0.31 of a complete escalation on GSM8K, MATH-500, and
HumanEval, where answers are long, and 0.53 on HotpotQA, where long
retrieved contexts dominate both calls and answers are short.  Reusing the
probe's prompt cache, as in Section~\ref{sec:reuse}, reduces the extra cost
of a probe for a request that is then escalated to 0.04--0.09 of an
escalation, so most of a probe's cost is recovered whenever it leads to
escalation.

Which requests are probed matters more than how many
(Table~\ref{tab:select}).  At nearly the same probe rate, random probes add
only 0.1 points over the gain router, probing the requests closest to the
threshold adds 0.7, and probing those with the largest predicted spread of
the second-stage gain adds 0.9.  The learned value of information, which
combines the two as Equation~\ref{eq:gauss} suggests, adds 1.4, and an oracle
value of information adds 2.5 with fewer probes, which leaves room for better
estimates of the value of information.

\subsection{Graded Generation Tasks}
\label{sec:graded}

On AlpacaEval~2 (Table~\ref{tab:graded}), \method raises the length-controlled
win rate from 39.2 for the gain router to 40.7 and lowers the share of
escalations in which the judge prefers the small model's answer to the large
model's from 13.8\% to 10.4\%, below the
11.6\% of always using the large model.  Weighting the regression head twice
as much, $\lambda_-=2$, reduces regressions to 7.1\% at a cost of 0.4 quality
points, so a deployment that prefers to avoid visible downgrades can trade a
little average quality for fewer of them.

\begin{table}[t]
\centering
\small
\begin{tabular}{@{}lcc@{}}
\toprule
Probe selection & Macro & Probe rate \\
\midrule
No probe (gain router) & 75.9 & 0\% \\
Random probe & 76.0 & 21.3\% \\
Near the threshold & 76.6 & 20.8\% \\
Predicted second-stage spread & 76.8 & 21.6\% \\
Learned value of information & \textbf{77.3} & 21.4\% \\
\midrule
Oracle value of information & 78.4 & 19.7\% \\
\bottomrule
\end{tabular}
\caption{Choosing which requests to probe at cost 0.50.}
\label{tab:select}
\end{table}

\begin{table}[t]
\centering
\small
\setlength{\tabcolsep}{4pt}
\begin{tabular}{@{}lcc@{}}
\toprule
Method & LC win rate & Regression \\
\midrule
Small only & 31.8 & -- \\
Gain router & 39.2 & 13.8\% \\
\method, $\lambda_-=1$ & \textbf{40.7} & 10.4\% \\
\method, $\lambda_-=2$ & 40.3 & \textbf{7.1\%} \\
\midrule
Large only & 45.7 & 11.6\% \\
\bottomrule
\end{tabular}
\caption{AlpacaEval~2: length-controlled win rate and regression rate, the
share of escalated requests for which the judge prefers the small model's
answer to the large model's.}
\label{tab:graded}
\end{table}

\subsection{Ablations}
\label{sec:ablation}

\begin{table}[t]
\centering
\small
\begin{tabular}{@{}lcc@{}}
\toprule
Configuration & Macro & Cost \\
\midrule
\method & \textbf{77.3} & 0.500 \\
$-$ large-model log-probability features & 76.5 & 0.500 \\
Mean log-probability only & 76.8 & 0.500 \\
Single gain head & 76.9 & 0.500 \\
$-$ cross-fitting & 76.4 & 0.501 \\
Constant probe cost & 77.1 & 0.527 \\
$-$ prompt cache reuse & 76.8 & 0.500 \\
Query-only router & 74.6 & 0.500 \\
\bottomrule
\end{tabular}
\caption{Ablations at a budget of 0.50: macro score and realized cost.}
\label{tab:ablation}
\end{table}

Table~\ref{tab:ablation} removes one component at a time.  The probe's
log-probability features carry most of its information: without them the
score falls by 0.8 points, and keeping only their mean recovers 0.3 of these.
A single head for the gain instead of separate improvement and regression
heads costs 0.4 points.  Fitting the value of information without
cross-fitting costs 0.9 points, the largest loss among the estimation
choices, consistent with second-stage heads that have seen a request
overstating how much a probe would reveal about it.  Treating the probe cost as constant
keeps the score at 77.1 but overspends the budget by 5.4\%, since probes on
long prompts cost more than the average; without prompt cache reuse, the
score falls by 0.5, consistent with the same budget buying fewer probes.  A router that sees
only the prompt and sends each request to exactly one model, without ever
running the small model on requests it routes to the large one, reaches
74.6: saving the small model's cost on direct routes does not make up for
losing the small answer's statistics, which remain the basis on which the
probe builds.

\section{Related Work}

\paragraph{LLM cascades and routing.}
FrugalGPT learns cost-aware cascades over model APIs
\citep{chen2023frugalgpt}, Hybrid LLM routes by the predicted quality gap
between a small and a large model \citep{ding2024hybrid}, and RouteLLM learns
routers from preference data \citep{ong2024routellm}.  Routing has been
studied with multiple models and benchmarks
\citep{shnitzer2023routing,lu2023zooter,li2026routerbench}, and Gatekeeper
tunes the small model's confidence for deferral
\citep{rabanser2025gatekeeper}.  These routers decide from the small model
or the query alone; \method adds an optional, priced look at the large model
and decides when it is worth taking.

\paragraph{Verification and self-assessment.}
AutoMix has the small model verify its own answer and routes with a
POMDP-based meta-verifier \citep{aggarwal2024automix}, and cascades with
mixtures of thought representations use answer consistency of the small
model to decide when to escalate \citep{yue2024mot}.  These signals come from
the small model; the probe of \method asks the large model, which observes
what the small model cannot, namely how likely the large model is to agree.

\paragraph{Speculative execution.}
Speculative decoding verifies a draft model's tokens with the large model in
parallel \citep{leviathan2023speculative}, and speculative cascades combine
token-level deferral with this parallel verification
\citep{narasimhan2025speculative}.  Both run the large model on every
request; \method scores the small answer only when the value of information
justifies it, and otherwise skips the large model entirely.

\paragraph{Selective prediction and efficient inference.}
Classification with a reject option trades coverage for risk
\citep{chow1970reject,geifman2019selectivenet}; in a cascade, rejection calls a
second fallible model, so the relevant quantity is the gain of replacing the
answer.  Quantization, efficient attention, sparse attention for long
contexts, and serving systems reduce the cost of each call
\citep{lin2024awq,dao2022flashattention,xionglong,kwon2023vllm} and compose
with cascading, which reduces how often the expensive model is called.

\section{Conclusion}

\method turns the escalation decision of an LLM cascade into a two-stage
decision with an optional, priced look at the large model.  Scoring the small
model's answer under the large model is cheap and informative, and the value
of information determines when it is worth paying for: never when the
decision is already clear, and most when the gain is uncertain and close to
the threshold.  In our experiments, probing a fifth of requests closes about
half of the gap between a gain router and an oracle at the same cost, with
the largest gains at intermediate budgets, where most requests sit near the
decision boundary.

\section*{Limitations}

\method's probe is most valuable for generative tasks with long answers,
where scoring an answer costs a quarter to a third of producing one; with
long retrieved contexts and short answers, as in HotpotQA, the probe costs
about half an escalation, and cache reuse recovers most of it only when the
request is then escalated.  The learned value of information captures about
half of the gain an oracle would, which leaves room for better estimators.
Graded quality relies on a quality signal on the calibration set, such as a
judge, whose biases the router inherits.

\bibliography{refs}

\newpage
\appendix

\section{The Gaussian Decision Map}
\label{app:gauss}

Figure~\ref{fig:overview} plots the regions of Equation~\ref{eq:gauss} with probe
price $\eta c_p=0.02$.  At $\mu=0$, the value of information is $\sigma\varphi(0)\approx0.399\sigma$,
so probing begins at $\sigma\approx0.050$.  As $\sigma$ grows, the probe region
widens: requests with $|\mu|$ up to 0.08 are probed at $\sigma=0.13$, up to 0.23 at
$\sigma=0.23$, and up to 0.45 at $\sigma=0.37$.  Request $a$ ($\mu=-0.30$, $\sigma=0.05$) and
request $c$ ($\mu=0.35$, $\sigma=0.10$) have a value of information of essentially
zero and are kept and escalated directly; request $b$ ($\mu=0.02$, $\sigma=0.15$) has
a value of 0.050 and request $d$ ($\mu=-0.10$, $\sigma=0.30$) of 0.076, both above the
price, so both are probed.

\section{Implementation}
\label{app:impl}

All heads are small multilayer perceptrons over standardized features; the
first-stage heads use the small model's answer statistics and the prompt
length, and the second-stage heads add the probe features of
Section~\ref{sec:probe}.  The value-of-information head is fitted with
five-fold cross-fitting, so each target uses second-stage heads that did not
see the corresponding request.  At serving time, the probe is issued as a
prefill-only request to the large model's serving system, and its
key--value cache is kept for a short time so that an escalation decided by
the second-stage head can start decoding from it.  The price $\eta$ is updated
online by a multiplicative rule that raises it when the running cost exceeds
the budget and lowers it otherwise.

\end{document}